\documentclass[11pt]{article}
\usepackage[margin=1in]{geometry}
\usepackage[utf8]{inputenc}
\usepackage[T1]{fontenc}
\usepackage{lmodern}
\usepackage{microtype}
\usepackage{amsmath,amssymb}
\usepackage{graphicx}
\usepackage{booktabs}
\usepackage{multirow}
\usepackage{xcolor}
\usepackage[numbers]{natbib}
\usepackage[colorlinks=true,linkcolor=blue,citecolor=blue,urlcolor=blue]{hyperref}
\usepackage{cleveref}

\newcommand{\dash}{\textsc{Dash}}

\title{DASH: Drafting from Activations and State of Hybrids}
\author{Wentao Lu \quad Li Wan  \quad Jesse Clark \\ Celeris}
\date{December 2026}

\begin{document}
\maketitle

\begin{abstract}
Speculative decoding speeds up generation by letting a small drafter
propose several tokens that the target model verifies in one forward
pass. Current block drafters condition on the target's hidden states,
a design built for attention-only models. Hybrid targets that
interleave gated linear-attention (GDN) layers with full attention
carry much of their context in a recurrent state, which these
drafters never see. We present \dash{} (Drafting from Activations and State of Hybrids), a block drafter for hybrid
targets that reads the target's GDN recurrent state alongside its
hidden states.
Three further parts sit on top of that read:
a weight-shared second drafting pass, a low-rank refiner on the
draft logits, and a carry of the target's hidden states at rejected
positions into the next round. Its candidates are verified as a
tree ranked by a learned selector.

We train \dash{} on Qwen3.8-27B, distilling the target's own greedy
continuations: 2.6M rows, 5.85B tokens, thinking on and off.
Across 14 benchmarks spanning math, code, tool use and chat, \dash{}
accepts 7.07 tokens per verify round on average, against 4.37 for the
released DFlash2 drafter ($1.62\times$). On math and code it reaches
9.28 on MATH-500 (DFlash2: 5.47), 9.23 on HumanEval (5.32) and 8.97 on
GSM8K (5.41). It leads on every one of the 14 benchmarks, from
$1.51\times$ on Arena-Hard v2 to $1.73\times$ on HumanEval.
With thinking on, where accepted lengths are shorter for both
drafters, \dash{} accepts 4.58 tokens per round on eight public
benchmarks against DFlash2's 3.03 ($1.51\times$).
Every output is
checked token by token against the target's greedy decode; all of
\dash{}'s divergences are bf16 near-ties.

\end{abstract}

\section{Introduction}
\label{sec:intro}

\begin{figure}[t]
  \centering
  \includegraphics[width=\textwidth]{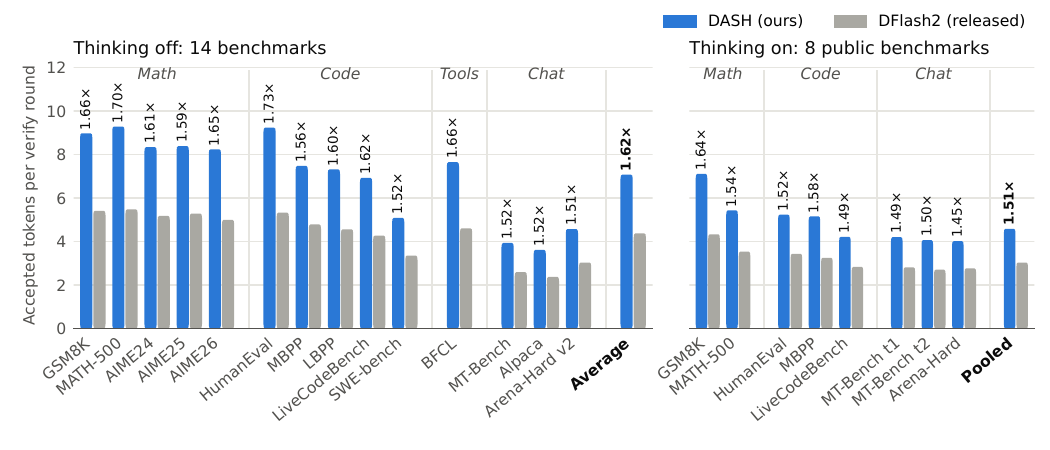}
  \caption{Accepted tokens per verify round for \dash{} and the released
    DFlash2 drafter on Qwen3.8-27B, grouped by domain. Labels give \dash{}'s
    multiple over DFlash2. Left: 14 benchmarks with thinking off; \dash{}
    leads on every one, by $1.62\times$ on average (7.07 vs 4.37). Right:
    8 public benchmarks with thinking on, where both drafters accept fewer
    tokens; \dash{} leads on every one, by $1.51\times$ pooled (4.58 vs
    3.03). Each drafter runs in its own decoding loop;
    \cref{sec:experiments} adds a like-loop comparison.}
  \label{fig:acceptance}
\end{figure}

Large language models generate one token per forward pass, and at small
batch sizes each pass is bound by reading the weights from memory,
leaving the arithmetic unused. Speculative
decoding~\cite{leviathan2023fast,chen2023accelerating} uses that idle
arithmetic: a small drafter proposes several tokens, and the target
model checks them all in one forward pass, keeping the longest prefix it
agrees with. Under greedy decoding the output is exactly the target's
own. The speed-up is set by how many draft tokens the target accepts per
verify round, and by how cheap the drafter is.

The strongest recent drafters are block drafters.
DFlash2~\cite{chen2026dflash,zlab2026dflash2} drafts a whole block of positions in
parallel, conditioned on hidden states tapped from several of the
target's layers, and a learned selector ranks the candidate tokens. This
conditioning assumes the target is a transformer, where the hidden
states, together with the attention cache, are the target's whole view
of the context.

Hybrid targets break that assumption. Qwen3.8-27B~\cite{qwen2026qwen38}
interleaves 48 gated linear-attention (Gated DeltaNet,
GDN)~\cite{yang2025gated} layers with 16 full-attention layers,
one in every four.
A GDN layer does not keep a cache of past tokens. Instead it compresses
the context into a fixed-size recurrent state that it updates at every
token. Most of the model's layers therefore carry their memory of the
context in state that a hidden-state drafter never reads. Hybrids are
becoming a common choice for long-context serving~\cite{qiu2026qwen38next,kimi2025linear,minimax2025minimax01,lieber2024jamba}, so a drafter that sees only the hidden states is
missing much of what the target knows about the context.

We present \dash{} (Drafting from Activations and State of Hybrids), a
drafting recipe for hybrid targets. \dash{} starts from DFlash2's block
drafter and its fused read of the target's hidden states, and adds four
parts:
\begin{itemize}
  \item a state read: drafter layers attend to the target's GDN
    recurrent state at four GDN layers spread through its depth;
  \item a second drafting pass, with shared weights, that re-drafts the
    block from the first pass's guesses;
  \item a low-rank refiner on the draft logits, adapted from
    xPress~\cite{wang2026xpress};
  \item a carry of the target's hidden states at the rejected positions
    of one round into the next, which applies carryover
    drafting~\cite{koo2026carryover} to our
    drafter.
\end{itemize}
At decode time \dash{}'s candidates are verified as a tree of up to 16
nodes, ranked by the selector~\cite{oh2026bastion,miao2023specinfer,chen2024sequoia}.
Each new part starts at zero, so at the moment it is added the drafter
is unchanged.

We train \dash{} on Qwen3.8-27B by distilling the target's own greedy
continuations: 2.6M rows and 5.85B tokens, with thinking both on and
off.
The result is a large gain in acceptance (\cref{fig:acceptance}). Across
14 benchmarks spanning math, code, tool use and chat, \dash{} accepts
7.07 tokens per verify round on average, against 4.37 for the released
DFlash2 drafter ($1.62\times$), and it leads on every benchmark.
With thinking on it accepts 4.58 tokens per round against 3.03
($1.51\times$).
Every output is checked token by token against the target's greedy
decode.

Part of that gap is the decoding loop, since the released DFlash2 runs
its own chain at block 8 and \dash{} runs a tree. We therefore also
compare drafters inside one loop. Under \dash{}'s tree loop, a
DFlash2-architecture drafter fine-tuned on the same target trails
\dash{} on all 14 benchmarks, by 0.54 tokens per round on average.
\Cref{sec:experiments} gives the full like-loop table, and
\cref{sec:ablations} ablations of the decoding loop and of training.

Our contributions are:
\begin{enumerate}
  \item \dash{}, a drafting recipe for hybrid targets that combines a
    read of the target's GDN recurrent state with a weight-shared second
    pass, a logit refiner, a rejected-position carry and a
    selector-ranked tree (\cref{sec:method}).
  \item A training procedure that grows the drafter in three
    warm-started stages, each new part starting at zero
    (\cref{sec:training,sec:ablations}).
  \item Acceptance results on Qwen3.8-27B across 14 benchmarks, thinking
    on and off, with every output checked token by token against the
    target's greedy decode and like-loop comparisons that separate the
    drafter from the decoding loop (\cref{sec:experiments}).
\end{enumerate}

\section{The \dash{} drafter}
\label{sec:method}

\begin{figure}[t]
  \centering
  \includegraphics[width=\textwidth]{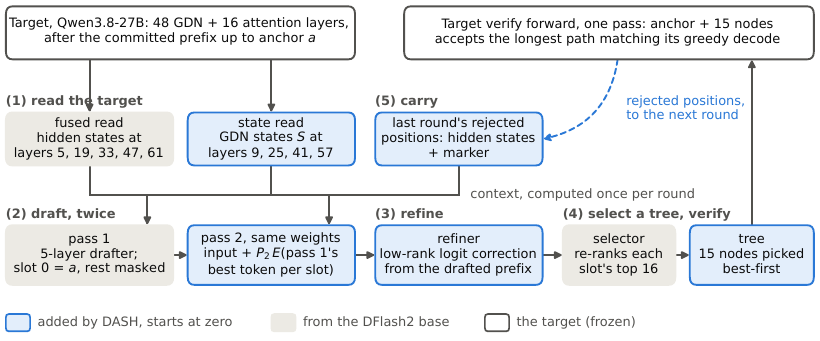}
  \caption{One round of \dash{}. (1) The drafter reads the target after the
    committed prefix: the fused hidden states, as in DFlash2, and the GDN
    states (\cref{sec:read}). (2) It drafts the 16-slot block twice with the
    same weights; pass 2 sees pass 1's best tokens (\cref{sec:draft}).
    (3) A refiner corrects the logits from the drafted prefix. (4) The
    selector ranks candidates, a tree of 15 nodes is picked best-first, and
    the target verifies it in one forward pass (\cref{sec:tree}).
    (5) The hidden states at the rejected positions join the next round's
    context (\cref{sec:carry}). Blue parts are added by \dash{} and start
    at zero, so each leaves the drafter unchanged when it is added.}
  \label{fig:overview}
\end{figure}
\Cref{fig:overview} shows one round of \dash{}. The subsections below follow it in order.

\subsection{Preliminaries}
\label{sec:prelim}

\paragraph{Notation.}
The target has 64 layers: 48 Gated DeltaNet (GDN) layers and 16
full-attention layers, one in every four.
A round starts at an anchor position $a$, the last token the target has
committed. The drafter proposes tokens for the positions
$a{+}1, \dots, a{+}15$, and the target verifies them in one forward pass.

\paragraph{Acceptance.}
Let $A_r$ be the number of draft tokens the target accepts in round $r$:
the length of the longest prefix of the draft that matches the target's
greedy choice at each position. We report
\begin{equation}
  \tau = \frac{\sum_r A_r}{\#\text{rounds}},
\end{equation}
the accepted draft tokens per verify round. We do not count the bonus
token that the target itself produces at the first mismatch. Papers that
count it report $\tau + 1$. With a 16-slot block, $A_r$ is at most 15.

\paragraph{GDN layers.}
A GDN layer~\cite{yang2025gated} keeps no cache of past tokens. Per
value head it keeps a recurrent state $S \in \mathbb{R}^{128 \times 128}$
and updates it at every token $t$:
\begin{align}
  S &\leftarrow e^{g_t} S, \\
  S &\leftarrow S + k_t \big(\beta_t (v_t - S^{\top} k_t)\big)^{\top}, \\
  o_t &= S^{\top} q_t,
\end{align}
where $q_t$ and $k_t$ are L2-normalised, $\beta_t \in (0, 1)$ is a learned
write strength, and $g_t \le 0$ a learned decay. In Qwen3.8-27B each GDN
layer has 16 key heads and 48 value heads, both of dimension 128, and the
state is kept in fp32.
The state after position $a$ is a fixed-size summary of the whole prefix.

\paragraph{The DFlash2 base.}
\dash{} starts from DFlash2's block drafter~\cite{chen2026dflash,zlab2026dflash2},
a 5-layer transformer of the target's width (hidden 5{,}120, MLP 17{,}408).
Its block has 16 slots: slot 0 holds the true anchor token and slots
1--15 a mask token, embedded with the target's frozen embedding. Slot $k$
predicts the token at $a{+}k$ through the target's frozen output head.
Inside the block, attention is not causal, so all 15 slots are drafted in
one forward. The drafter conditions on the target through a fused read: the
target's hidden states at layers 5, 19, 33, 47 and 61 are concatenated,
projected to the drafter width, and supplied as attention context in every
drafter layer.
We use a 4{,}096-token context window behind the anchor. A grouped causal
convolution along the block (kernel 2, groups 16) sits around each layer's
attention and MLP, as in DFlash2.

\paragraph{The selector.}
DFlash2's selector re-ranks each slot's 16 most likely tokens, given the
token chosen at the slot before:
\begin{equation}
  s_j(c \mid p) = l_j(c) + \big\langle A(p) \odot P h_j,\; B(c) \big\rangle,
\end{equation}
where $l_j$ is slot $j$'s logit, $h_j$ its final hidden state, $P$ a
projection to rank 256, and $A$ and $B$ per-token codebooks of rank 256 for
the preceding token $p$ and the candidate $c$. Under greedy decoding the
drafter walks the block left to right, taking the best-scoring candidate at
each slot, with the anchor as slot 0's predecessor. We write
$p_{\mathrm{sel}}(c \mid p)$ for the softmax of these 16 scores.

\paragraph{Lossless verification.}
In a chain, the target runs one forward over $[a, d_1, \dots, d_{15}]$ and
accepts the longest prefix that matches its own greedy choices. On a hybrid
target this needs one step more than on a transformer: the verify forward
also advances every GDN state through the rejected tokens, and the state
cannot be cropped back the way a KV cache can. We therefore save the GDN
and convolution states before verifying, restore them after acceptance,
and re-run the committed tokens. In a tree, each branch needs its own copy
of the GDN state; we duplicate the states at each branch point and verify
every branch in the same forward.
Either way the committed output is exactly the target's own greedy decode,
which we check token by token for every output (\cref{sec:experiments}).

\subsection{Reading the hybrid target}
\label{sec:read}

\dash{} keeps the fused read of hidden states unchanged and adds a state
read: four drafter layers read the target's GDN state directly.

\paragraph{The state read.}
Drafter layers 2, 3, 4 and 5 each read one target GDN layer, at depths 9,
25, 41 and 57, spread through the target. The first drafter layer has no
state read. The read reuses the GDN layer's own operation, with the query
taken from the drafter: for a drafter hidden state $h_t$ at slot $t$,
\begin{align}
  q_t &= \operatorname{normalise}(W_q h_t), \\
  o_t &= S^{\top} q_t, \\
  \mathrm{out}_t &= W_o \operatorname{RMSNorm}(o_t),
\end{align}
where $q_t$ has 16 heads of 128 dimensions, shared across the 48 value
heads as in GDN, $o_t$ is computed per value head in fp32, and $W_o$ maps
back to width 5{,}120. The result is added to the residual stream after the
layer's attention and before its MLP: $h_t \leftarrow h_t + \mathrm{out}_t$.
$S$ is the target's state after the committed prefix, so all slots in the
block read the same state. $W_o$ starts at zero, so a newly added state
read leaves the drafter's output unchanged. Each read adds 41.9M
parameters, 167.8M for the four.

\paragraph{The form of the read.}
GDN's own output is a linear read of its state with a learned query,
$o = S^{\top} q$. The state read asks the same state a different question:
the query comes from what the drafter is drafting rather than from the token
the target is processing. The cost is one small matrix product per head per
slot, independent of the context length.

\subsection{Drafting the block}
\label{sec:draft}

\paragraph{Two passes.}
A single non-causal pass drafts every slot without knowing what the other
slots chose. \dash{} runs the drafter twice with the same weights. Pass 2's
input at each slot $j \ge 1$ is pass 1's input plus a projection of the
embedding of pass 1's best token at that slot:
\begin{equation}
  x^{(2)}_j = x^{(1)}_j + P_2\, E\big(\arg\max \text{pass 1}_j\big),
\end{equation}
where $P_2$ is a $5{,}120 \times 5{,}120$ matrix that starts at zero, so
pass 2 starts identical to pass 1. The context (fused read, state read) is
computed once per round and shared by both passes. Pass 2's output is the
draft. $P_2$ adds 26.2M parameters.

\paragraph{Refiner.}
A low-rank refiner~\cite{wang2026xpress} corrects pass 2's
logits using the tokens drafted before each slot. For slots
$k = 0, \dots, 14$ it forms a rank-256 code $a_k$ from the slot's hidden
state, the block's mean hidden state, and the embedding of the token
drafted at the slot before; mixes the codes causally along the block with a
strictly lower-triangular per-channel matrix $L$; passes them through a
small MLP; and adds the result to the logits:
\begin{align}
  c_k &= a_k + \textstyle\sum_{j<k} L_{k,j} \odot a_j, \\
  z_k &= c_k + \operatorname{MLP}(c_k), \\
  l'_k &= l_k + \operatorname{lm\_head}(W_r z_k).
\end{align}
$W_r$ and $L$ start at zero, so a newly added refiner leaves the logits
unchanged. In the tree loop we use, each refined row is computed on the
node's own prefix, so the refiner needs no iteration. It adds 5.8M
parameters.

\subsection{Selecting and verifying a tree}
\label{sec:tree}

\paragraph{Selector training.}
The selector is trained with a 16-way cross-entropy on the true next token
among the slot's 16 candidates. Where the true token is not among them,
DFlash2's recipe drops the position; we instead put the true token in place
of the weakest candidate, so every position trains the selector, and we
weight the term by 0.25 against the distillation loss. We call this term
W4-bc.

\begin{figure}[t]
  \centering
  \includegraphics[width=\textwidth]{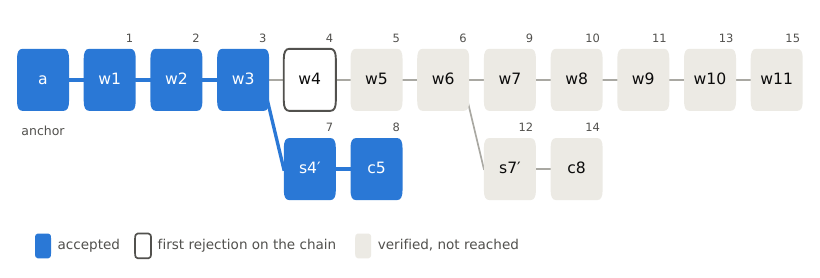}
  \caption{How \dash{} builds and verifies its tree. The selector's chain
    runs along the top ($w_1, \dots, w_{11}$); siblings ($s'$, the
    selector's next-ranked token at a slot) and each sibling's one child
    hang below it. The 15 nodes are picked best-first by the probability of
    being reached; the small numbers give the order. The target verifies
    all 16 tokens (the anchor $a$ and the 15 nodes) in one forward pass.
    Here it rejects the chain at $w_4$ but accepts the sibling $s'_4$ and
    its child $c_5$, so the round accepts 5 tokens where the chain alone
    would accept 3. Probabilities are illustrative; the tree is built by
    the same rule as the decode loop.}
  \label{fig:tree}
\end{figure}

\paragraph{The tree.}
The verify forward has room for 16 tokens, which are the anchor and 15
draft nodes. A chain spends all 15 on one path. \dash{} spends them on a
tree around the selector's chain, chosen best-first by the probability that
each node is reached:
\begin{itemize}
  \item Chain nodes: the selector's walk $w_1, \dots, w_{15}$. The yield of
    the chain up to slot $j$ is the product of $p_{\mathrm{sel}}$ along it.
  \item Siblings: at slot $j$, the selector's next three candidates after
    $w_j$ (conditional ranks 2--4). A sibling's yield is the chain's yield
    up to $j{-}1$ times its own $p_{\mathrm{sel}}$. Siblings are allowed at
    any slot up to one past the chain's current end.
  \item Children: each chosen sibling may take one child, the selector's
    best token at slot $j{+}1$ given that sibling. The tree is at most two
    nodes deep off the chain.
\end{itemize}
At each of the 15 picks we add the candidate node with the highest yield,
breaking ties chain first, then sibling, then child, then earlier slot. The
target verifies the whole tree in one forward with a tree attention mask
and a GDN state copy per branch (\cref{sec:prelim}), and accepts the
longest path that matches its greedy decode. Best-first expansion over
path-probability products follows BASTION~\cite{oh2026bastion}; our node set is a restriction of theirs, scored with the
selector's probabilities, at a fixed budget of 16.
\Cref{fig:tree} shows an example: the chain alone would have accepted 3
tokens; a sibling at slot 4 and its child raise that to 5.

\subsection{Carrying the rejected positions}
\label{sec:carry}

When the target rejects part of a block, the verify forward has still
computed its hidden states at every rejected position. A normal round
throws them away. \dash{} keeps them for one round, following carryover
drafting~\cite{koo2026carryover}. After a round
that accepts $A < 15$ tokens, the target's tapped hidden states at the
rejected positions $a{+}A{+}1, \dots, a{+}15$ pass through the drafter's
fused-read projection, receive a learned marker vector, and join the next
block's attention context at their true positions. They are replaced every
round. The marker starts at zero, so a newly added carry leaves the drafter
unchanged; it adds 5{,}120 parameters. In the tree loop we carry the
chain's rejected nodes, not the siblings. The carry costs no extra target
compute: the states come from a verify forward that already ran.

The final drafter has 2{,}124{,}179{,}968 parameters, against
1{,}924{,}404{,}480 for the released DFlash2 drafter.

\section{Training}
\label{sec:training}

\subsection{Data}
\label{sec:data}

\dash{} is distilled from the target's own outputs. For each training
prompt we generate the target's greedy continuation (temperature 0, bf16,
the target's own chat template) and train the drafter to predict it. Each
prompt is used twice, once with thinking off and once with thinking on
(reasoning effort ``xhigh''), so a single drafter serves both modes.
Continuations are capped at 1{,}024 tokens. A seeded 25\,\% of the
thinking-on rows with short or medium prompts are extended to 4{,}096.

The pool has 2{,}598{,}170 rows: 1{,}299{,}085 prompts in two modes,
5.85B tokens in all, of which 3.68B are prompt and 2.17B continuation
(\cref{tab:data}). Prompts come from chat
(WildChat~\cite{zhao2024wildchat}, UltraChat~\cite{ding2023ultrachat}),
math (GSM8K~\cite{cobbe2021gsm8k}, MATH~\cite{hendrycks2021math},
NuminaMath-1.5~\cite{numina2025numinamath15,li2024numinamath},
OpenMathInstruct-2~\cite{toshniwal2025openmathinstruct2}), code
(evol-codealpaca~\cite{theblackcat2023evolcodealpaca,luo2024wizardcoder},
self-oss-instruct-sc2~\cite{wei2024starcoder2instruct,wei2024selfcodealign},
UltraInteract~\cite{yuan2025eurus},
github-code-clean~\cite{codeparrot2022githubcodeclean}), general
instruction data
(open-perfectblend~\cite{labonne2024openperfectblend,xu2024perfectblend},
MT-Bench~\cite{zheng2023judging}), and long documents
(Qasper~\cite{dasigi2021qasper}, arXiv~\cite{cohan2018discourse} and
GovReport~\cite{huang2021govreport}, Wikipedia~\cite{wikimedia2023wikipedia},
Multi-News~\cite{fabbri2019multinews}) for prompts of 2k--16k tokens. Training balances the two modes
by supervised positions, 50/50 within a 48/52 band.

\begin{table}[t]
  \centering
  \small
  \caption{Training data. Each prompt appears twice, with thinking off and
    on; each row is the prompt plus the target's own greedy continuation.
    Tokens in millions.}
  \label{tab:data}
  \begin{tabular}{l p{4.1cm} rrrr}
    \toprule
    Set & Content (prompts) & Prompts & Rows & Prompt tok. & Cont.\ tok. \\
    \midrule
    Short & math 291{,}200; chat 127{,}296; code 3{,}411 & 421{,}907 & 843{,}814 & 105.5 & 570.5 \\
    Short, extension & math 260{,}000; chat 227{,}500; code 162{,}500 & 650{,}000 & 1{,}300{,}000 & 224.2 & 1{,}171.4 \\
    Long & 2k, 4k, 8k, 16k-token prompts & 183{,}043 & 366{,}086 & 2{,}005.5 & 340.5 \\
    Long, 16k fill & 16k-token prompts & 44{,}135 & 88{,}270 & 1{,}345.4 & 84.9 \\
    \midrule
    Total & & 1{,}299{,}085 & 2{,}598{,}170 & 3{,}680.5 & 2{,}167.3 \\
    \bottomrule
  \end{tabular}
\end{table}

\paragraph{Decontamination.}
We drop a training prompt if it matches an evaluation prompt exactly after
normalisation, shares a 13-token span with one, or (for math) has the same
set of numbers. The DSpine evaluation subsamples (\cref{sec:experiments})
were then drawn only from prompts with no exact or $\geq 50\,\%$ 13-gram
overlap with the training pool.
MACRO-14 has no exact and two $\geq 50\,\%$ overlaps with the pool.
FT27 (\cref{sec:growing}) saw some HumanEval and MT-Bench test prompts
in training; \dash{}'s lead is about the same on them.

\subsection{Objective}
\label{sec:objective}

\paragraph{Anchors.}
Each training sequence is a prompt and its continuation. We pick 16
anchors per sequence at 64-token boundaries in the continuation (all of
them if there are fewer), and at each anchor the drafter drafts the next
block of 15 tokens from the target's state at that anchor.

\paragraph{Distillation.}
At each drafted slot the drafter matches the target's next-token
distribution: we take the target's 64 most likely tokens at temperature
1, renormalise them to $q$, and minimise the cross-entropy
$-\sum_i q_i \log p(i)$. Earlier slots matter more, because a block is
accepted from the left: slot $k$ ($k = 0, \dots, 14$) is weighted by
$e^{-k/7}$. The teacher runs online, in the same step, rather than from
stored distributions.

\paragraph{Selector.}
The W4-bc term of \cref{sec:tree} is added with weight 0.25.

\paragraph{Two passes and the refiner.}
The loss is applied to both passes, with pass 1 at half weight:
\begin{equation}
  \mathcal{L} = \mathcal{L}(\text{pass 2}) + 0.5\,\mathcal{L}(\text{pass 1}) + 0.25\,\mathcal{L}_{\mathrm{sel}}(\text{pass 2}).
\end{equation}
The refiner's output is trained the same way, with the base logits' loss
kept beside it at a weight that falls from 0.6 to 0.2 over training, plus
a term on the refined logits given the drafter's own (not the true)
earlier tokens.

\paragraph{Carry.}
The carry of \cref{sec:carry} is trained the way it is used: draft,
verify, draft again. For half of the anchors (a seeded coin), the drafter
first drafts the block without gradients, the target verifies it, and the
drafter is then trained at the first rejected position with the rejected
positions' hidden states in its context. The other half train without a
carry. Rows longer than 10{,}329 tokens always train without one, to fit
in memory.

\subsection{Growing the drafter one part at a time}
\label{sec:growing}

\dash{} was not trained from scratch. It was grown in three stages, each
starting from the last, and each new part entered at zero, so the drafter
it was added to was unchanged at the first step:
\begin{enumerate}
  \item FT27: the released DFlash2 drafter for Qwen3.8-27B, fine-tuned
    from block 8 to block 16 on the target's continuations of 10{,}142
    prompts (1{,}899 steps, learning rate $6 \times 10^{-5}$).
  \item V1: FT27 plus the state read, trained on 1.19M rows (9{,}321
    steps).
  \item \dash{}: V1 plus the second pass, the refiner and the carry,
    trained on the full pool of \cref{sec:data} (19{,}730 steps).
\end{enumerate}

\subsection{Optimisation}
\label{sec:optim}

We use Muon~\cite{jordan2024muon,liu2025muon} for the matrices (Newton--Schulz
with coefficients $(2, -1.5, 0.5)$, momentum 0.95, weight decay
$10^{-4}$) and AdamW for 1-D parameters and the selector codebooks. The
target's embedding and output head stay frozen. The learning rate is
$10^{-4}$, with 200 warm-up steps and a cosine decay to zero over 19{,}730
steps, one pass over the pool. Gradients are clipped at 1.0. We keep an
exponential moving average of the weights (decay 0.999) beside them; all
acceptance numbers in this paper use the raw weights, which the EMA does
not beat ($+0.008$ $[-0.035, +0.047]$ thinking off, $-0.012$
$[-0.068, +0.046]$ thinking on).

Training ran on one node of 8 H200 GPUs, 16 sequences per GPU (128 per
step).

\section{Acceptance results}
\label{sec:experiments}

\subsection{Setup}
\label{sec:exp-setup}

\paragraph{Target and decoding.}
The target is Qwen3.8-27B at a fixed revision, decoding greedily in bf16.
We report $\tau$, the accepted draft tokens per verify round, without the
bonus token (\cref{sec:prelim}); add 1 to compare with papers that count it.

\paragraph{Benchmarks.}
We evaluate on two suites: MACRO-14 with thinking off, and DSpine with
thinking off and on.
\begin{itemize}
  \item \textbf{MACRO-14}: 14 benchmarks across math (GSM8K, MATH-500, AIME
    2024, 2025 and 2026), code (HumanEval, MBPP, LBPP, LiveCodeBench,
    SWE-bench), tool use (BFCL) and chat (MT-Bench, AlpacaEval, Arena-Hard
    v2); 506 prompts, 30--64 per benchmark, up to 2{,}048 new tokens.
  \item \textbf{DSpine}: 8 public benchmarks (GSM8K, MATH-500, MBPP,
    HumanEval, LiveCodeBench, both MT-Bench turns, Arena-Hard); 100 prompts
    per benchmark with thinking off and 50 with thinking on (79 and 50 for
    MT-Bench), up to 2{,}048 new tokens. The prompts are a seeded subsample
    of prompts with no overlap with our training pool (\cref{sec:data}).
\end{itemize}

\paragraph{Comparisons.}
We compare against the released DFlash2 drafter for the same target,
run in its own decoding loop~\cite{chen2026dflash,zlab2026dflash2}. Its loop is a
selector-ranked chain at its native block of 8. \Cref{sec:likeloop} adds
drafters run inside \dash{}'s loop for a like-for-like comparison.

\paragraph{Statistics.}
Every comparison is paired: both drafters run on the same prompts, and we
report the difference with a 95\,\% confidence interval from a bootstrap
over prompts (2{,}000 resamples; MT-Bench resampled by question).

\paragraph{Losslessness.}
Every output of every run is compared token by token with the target's own
greedy decode. An output passes if it is identical, or if it first differs
at a position where the two candidate tokens are within 2 bf16 ulps of each
other in the target's logits (a numerical tie that the target's own kernels
can break either way). Any other divergence withholds the prompt from the
run. Across all runs in this section, three outputs were withheld, none of
them \dash{}'s: one DFlash2 output (DSpine Arena-Hard, thinking on), and the
V1 and Uno outputs for the same MACRO-14 LBPP prompt.
\Cref{app:protocol} gives the details.

\subsection{Main results}
\label{sec:main}

\begin{table}[t]
  \centering
  \small
  \caption{MACRO-14, thinking off. $\tau$ is accepted draft tokens per
    round; $\Delta = \dash{} - \text{DFlash2}$, paired, with its 95\,\%
    confidence interval.}
  \label{tab:m14}
  \begin{tabular}{lrrrrl}
    \toprule
    Benchmark & $n$ & \dash{} & DFlash2 & Ratio & $\Delta$ [95\,\% CI] \\
    \midrule
    GSM8K         & 64 & 8.97 & 5.41 & 1.66 & $+3.56$ [3.07, 4.07] \\
    MATH-500      & 64 & 9.28 & 5.47 & 1.70 & $+3.82$ [3.55, 4.10] \\
    AIME 2024     & 30 & 8.33 & 5.17 & 1.61 & $+3.16$ [2.75, 3.61] \\
    AIME 2025     & 30 & 8.38 & 5.28 & 1.59 & $+3.10$ [2.62, 3.61] \\
    AIME 2026     & 30 & 8.23 & 4.99 & 1.65 & $+3.24$ [2.89, 3.59] \\
    HumanEval     & 32 & 9.23 & 5.32 & 1.74 & $+3.91$ [3.63, 4.19] \\
    MBPP          & 32 & 7.47 & 4.78 & 1.56 & $+2.69$ [2.44, 3.06] \\
    LBPP          & 32 & 7.31 & 4.56 & 1.60 & $+2.76$ [2.50, 3.06] \\
    LiveCodeBench & 32 & 6.92 & 4.27 & 1.62 & $+2.65$ [2.38, 2.96] \\
    SWE-bench     & 32 & 5.08 & 3.35 & 1.51 & $+1.72$ [1.58, 1.87] \\
    BFCL          & 32 & 7.64 & 4.60 & 1.66 & $+3.04$ [2.63, 3.47] \\
    MT-Bench      & 32 & 3.93 & 2.59 & 1.52 & $+1.34$ [1.16, 1.60] \\
    AlpacaEval    & 32 & 3.61 & 2.37 & 1.52 & $+1.24$ [1.13, 1.39] \\
    Arena-Hard v2 & 32 & 4.57 & 3.03 & 1.51 & $+1.54$ [1.25, 1.89] \\
    \midrule
    Average       &    & 7.07 & 4.37 & 1.62 & \\
    \bottomrule
  \end{tabular}
\end{table}

\begin{table}[t]
  \centering
  \small
  \caption{DSpine, thinking off and on. Columns as in \cref{tab:m14};
    ``pooled'' is total accepted tokens over total rounds across all
    prompts. With thinking on, one DFlash2 Arena-Hard output was withheld
    (\cref{sec:exp-setup}); its rows pair 49 and 399 prompts.}
  \label{tab:dspine}
  \begin{tabular}{lrrrrl}
    \toprule
    Benchmark & $n$ & \dash{} & DFlash2 & Ratio & $\Delta$ [95\,\% CI] \\
    \midrule
    \multicolumn{6}{l}{\emph{Thinking off}} \\
    GSM8K         & 100 & 9.11 & 5.14 & 1.77 & $+3.97$ [3.44, 4.58] \\
    MATH-500      & 100 & 8.92 & 5.20 & 1.72 & $+3.72$ [3.46, 3.99] \\
    MBPP          & 100 & 8.21 & 4.94 & 1.66 & $+3.26$ [2.87, 3.72] \\
    HumanEval     & 100 & 9.90 & 5.44 & 1.82 & $+4.46$ [3.81, 5.24] \\
    LiveCodeBench & 100 & 6.76 & 4.28 & 1.58 & $+2.48$ [2.32, 2.65] \\
    MT-Bench t1   &  79 & 4.59 & 2.93 & 1.57 & $+1.66$ [1.49, 1.88] \\
    MT-Bench t2   &  79 & 4.60 & 2.98 & 1.54 & $+1.62$ [1.46, 1.84] \\
    Arena-Hard    & 100 & 5.06 & 3.25 & 1.56 & $+1.81$ [1.67, 1.99] \\
    Pooled        & 758 & 6.36 & 3.95 & 1.61 & $+2.41$ [2.29, 2.54] \\
    \midrule
    \multicolumn{6}{l}{\emph{Thinking on}} \\
    GSM8K         &  50 & 7.10 & 4.33 & 1.64 & $+2.77$ [2.43, 3.29] \\
    MATH-500      &  50 & 5.43 & 3.53 & 1.54 & $+1.90$ [1.66, 2.23] \\
    MBPP          &  50 & 5.15 & 3.25 & 1.59 & $+1.91$ [1.75, 2.09] \\
    HumanEval     &  50 & 5.23 & 3.43 & 1.52 & $+1.79$ [1.56, 2.09] \\
    LiveCodeBench &  50 & 4.21 & 2.83 & 1.49 & $+1.38$ [1.24, 1.52] \\
    MT-Bench t1   &  50 & 4.20 & 2.81 & 1.49 & $+1.39$ [1.24, 1.55] \\
    MT-Bench t2   &  50 & 4.06 & 2.70 & 1.50 & $+1.36$ [1.23, 1.51] \\
    Arena-Hard    &  50 & 4.01 & 2.76 & 1.45 & $+1.27$ [1.12, 1.42] \\
    Pooled        & 400 & 4.58 & 3.03 & 1.51 & $+1.55$ [1.48, 1.63] \\
    \bottomrule
  \end{tabular}
\end{table}

\dash{} leads on every benchmark in both suites and both modes, and every
confidence interval is far from zero
(\cref{tab:m14,tab:dspine}). The lead is largest on math and most code
benchmarks (up to $1.82\times$, DSpine HumanEval) and smallest on
open-ended chat ($1.45$--$1.57\times$). Thinking on lowers acceptance for
both drafters, by about a quarter for \dash{} (6.36 to 4.58 pooled) and
DFlash2 alike (3.95 to 3.03), so the ratio falls only from $1.61\times$ to
$1.51\times$.

\subsection{Separating the drafter from the loop}
\label{sec:likeloop}

The comparison above changes two things at once: the drafter and the
decoding loop. To separate them we run two earlier drafters in \dash{}'s
own tree loop, on the same prompts:
\begin{itemize}
  \item \textbf{FT27}: the released DFlash2 drafter fine-tuned to block 16
    on the target's outputs (\cref{sec:growing}), i.e.\ DFlash2's
    architecture with our loop and some of our training;
  \item \textbf{V1}: FT27 plus the state read.
\end{itemize}

\begin{table}[t]
  \centering
  \small
  \caption{Like-loop comparison: all drafters but the last run in
    \dash{}'s tree loop (16 tokens). $\tau$, and the paired $\Delta$
    against \dash{} with its 95\,\% confidence interval.}
  \label{tab:likeloop}
  \begin{tabular}{lrrlrl}
    \toprule
    & MACRO-14 & \multicolumn{2}{c}{DSpine off, pooled} & \multicolumn{2}{c}{DSpine on, pooled} \\
    \cmidrule(lr){3-4} \cmidrule(lr){5-6}
    Drafter & $\tau$ & $\tau$ & $\Delta$ [95\,\% CI] & $\tau$ & $\Delta$ [95\,\% CI] \\
    \midrule
    \dash{}           & 7.07 & 6.36 &                            & 4.58 & \\
    V1                & 6.60 & 5.83 & $-0.54$ [$-0.59$, $-0.49$] & 4.34 & $-0.24$ [$-0.32$, $-0.16$] \\
    FT27              & 6.52 & 5.74 & $-0.62$ [$-0.67$, $-0.57$] & 4.24 & $-0.33$ [$-0.41$, $-0.26$] \\
    DFlash2, own loop & 4.37 & 3.95 & $-2.41$ [$-2.54$, $-2.29$] & 3.03 & $-1.55$ [$-1.63$, $-1.48$] \\
    \bottomrule
  \end{tabular}
\end{table}

On MACRO-14, FT27 and V1 trail \dash{} on all 14 benchmarks, by 0.54 and
0.46 tokens per round on average (\cref{tab:likeloop}). Read down the
table: moving DFlash2's architecture into \dash{}'s loop and training it on
the target's outputs (DFlash2 $\to$ FT27) accounts for most of the gap, and
the rest of \dash{}'s recipe adds 0.24--0.62 tokens per round on top,
6--11\,\%.

\subsection{Comparison with Uno}
\label{sec:uno}

Uno~\cite{sahoo2026uno,wan2026uno}
drafts differently: rather than a separate drafter, the target itself
carries a low-rank second weight set that drafts a block in one forward.
We compare against a Uno drafter for the same target, decoded with a
16-token tree. Its loop differs from \dash{}'s, so like the DFlash2 rows of
\cref{sec:main} this compares two systems, not two drafters
(\cref{tab:uno}).

\begin{table}[t]
  \centering
  \small
  \caption{\dash{} against Uno on DSpine. $\tau$, and $\Delta = \dash{} -
    \text{Uno}$, paired, with its 95\,\% confidence interval. The loops
    differ (\cref{sec:uno}).}
  \label{tab:uno}
  \begin{tabular}{lrrlrrl}
    \toprule
    & \multicolumn{3}{c}{Thinking off} & \multicolumn{3}{c}{Thinking on} \\
    \cmidrule(lr){2-4} \cmidrule(lr){5-7}
    Benchmark & \dash{} & Uno & $\Delta$ [95\,\% CI] & \dash{} & Uno & $\Delta$ [95\,\% CI] \\
    \midrule
    GSM8K         & 9.11 & 6.98 & $+2.13$ [1.76, 2.60] & 7.10 & 6.54 & $+0.56$ [0.33, 0.95] \\
    MATH-500      & 8.92 & 6.97 & $+1.96$ [1.73, 2.20] & 5.43 & 5.45 & $-0.03$ [$-0.22$, 0.23] \\
    MBPP          & 8.21 & 6.10 & $+2.10$ [1.69, 2.60] & 5.15 & 4.64 & $+0.52$ [0.32, 0.75] \\
    HumanEval     & 9.90 & 8.52 & $+1.38$ [1.09, 1.75] & 5.23 & 5.04 & $+0.19$ [$-0.13$, 0.51] \\
    LiveCodeBench & 6.76 & 5.48 & $+1.29$ [1.11, 1.45] & 4.21 & 4.31 & $-0.10$ [$-0.23$, 0.04] \\
    MT-Bench t1   & 4.59 & 4.11 & $+0.48$ [0.31, 0.70] & 4.20 & 4.35 & $-0.16$ [$-0.39$, 0.09] \\
    MT-Bench t2   & 4.60 & 4.39 & $+0.21$ [0.05, 0.42] & 4.06 & 4.28 & $-0.23$ [$-0.33$, $-0.12$] \\
    Arena-Hard    & 5.06 & 4.65 & $+0.42$ [0.28, 0.57] & 4.01 & 4.15 & $-0.14$ [$-0.28$, 0.01] \\
    \midrule
    Pooled        & 6.36 & 5.44 & $+0.93$ [0.82, 1.04] & 4.58 & 4.59 & $-0.01$ [$-0.09$, 0.06] \\
    \bottomrule
  \end{tabular}
\end{table}

With thinking off, \dash{} leads Uno on all eight benchmarks, by 0.93
tokens per round pooled. With thinking on the two are tied pooled
($-0.01$ [$-0.09$, 0.06]): \dash{} leads on GSM8K and MBPP, Uno on the
second MT-Bench turn, and the rest are within noise. On MACRO-14,
\dash{} leads Uno on 13 of the 14 benchmarks, by 0.25 to 2.06 tokens per
round; on Arena-Hard v2 the two are tied ($+0.04$ [$-0.26$, 0.39]).

\section{Serving throughput on H200}
\label{sec:throughput}

Higher acceptance only helps if it survives a real serving engine, where
\dash{}'s larger drafter and its tree verification cost time. We integrated
\dash{} into vLLM 0.28~\cite{kwon2023vllm}: the target's GDN states are read
in place, the tree is verified in one forward with a tree attention mask
and a GDN state per branch, and the tree is selected on the GPU. All of it
is written in Triton and PyTorch.

At batch size 1 on one H200, \dash{} is 3.6\,\% faster than DFlash2: 264.6
against 255.4 tokens per second. Both ran on the same GPU, on 96 prompts
from GSM8K, HumanEval and MT-Bench, and the output is lossless.

We also ported \dash{} to SGLang 0.5.23~\cite{zheng2024sglang}, which
already verifies trees on GDN targets with a state per tree node. At batch
size 1 on one H200, \dash{} (one-pass) is 9.3\,\% faster than SGLang's own
DFlash2 support: 266.4 against 243.6 tokens per second, on the same 96
prompts.

\section{Ablations}
\label{sec:ablations}

In this section, we remove one part of \dash{} at a time and measure what its contribution was. Decoding
ablations use the final drafter (\cref{sec:abl-decode}) while training ablations
come from the live training runs (\cref{sec:abl-train}).

\subsection{Decoding}
\label{sec:abl-decode}

We turn off one decoding part at a time on DSpine with thinking off (8
benchmarks, 758 prompts, up to 2{,}048 new tokens), and compare each run
with the full \dash{} loop on the same prompts and the same GPU
(\cref{tab:abl-decode}). Every output passed the losslessness check; none
was withheld.

\begin{table}[t]
  \centering
  \small
  \caption{Decoding ablations on DSpine, thinking off. $\tau$ with one
    part removed from \dash{}'s loop, and $\Delta = \text{full} -
    \text{variant}$, paired, with its 95\,\% confidence interval. Full =
    \dash{} as in \cref{tab:dspine}.}
  \label{tab:abl-decode}
  \begin{tabular}{lrrlrl}
    \toprule
    & & \multicolumn{2}{c}{Chain instead of tree} & \multicolumn{2}{c}{No carry} \\
    \cmidrule(lr){3-4} \cmidrule(lr){5-6}
    Benchmark & Full & $\tau$ & $\Delta$ [95\,\% CI] & $\tau$ & $\Delta$ [95\,\% CI] \\
    \midrule
    GSM8K         & 9.11 & 8.77 & $+0.34$ [$-0.01$, 0.60] & 8.88 & $+0.23$ [0.08, 0.36] \\
    MATH-500      & 8.92 & 8.37 & $+0.55$ [0.38, 0.72]    & 8.71 & $+0.21$ [0.06, 0.37] \\
    MBPP          & 8.21 & 7.45 & $+0.76$ [0.58, 0.93]    & 7.90 & $+0.31$ [0.02, 0.55] \\
    HumanEval     & 9.90 & 9.50 & $+0.40$ [0.10, 0.70]    & 9.80 & $+0.10$ [$-0.29$, 0.44] \\
    LiveCodeBench & 6.76 & 5.99 & $+0.77$ [0.59, 0.94]    & 6.53 & $+0.24$ [0.08, 0.38] \\
    MT-Bench t1   & 4.59 & 3.89 & $+0.70$ [0.61, 0.79]    & 4.33 & $+0.26$ [0.19, 0.33] \\
    MT-Bench t2   & 4.60 & 3.89 & $+0.72$ [0.60, 0.85]    & 4.36 & $+0.25$ [0.08, 0.37] \\
    Arena-Hard    & 5.06 & 4.35 & $+0.71$ [0.62, 0.82]    & 4.71 & $+0.36$ [0.26, 0.45] \\
    \midrule
    Pooled        & 6.36 & 5.64 & $+0.72$ [0.67, 0.78]    & 6.06 & $+0.30$ [0.24, 0.36] \\
    \bottomrule
  \end{tabular}
\end{table}

\paragraph{Tree.}
Replacing the 16-node tree with the selector-ranked chain, at the same
drafter, lowers acceptance by 0.72 tokens per round pooled, 13\,\% of the
chain's 5.64. The tree is ahead on all eight benchmarks; only GSM8K's
interval touches zero.

\paragraph{Carry.}
Turning off the carry of rejected positions lowers acceptance by 0.30
tokens per round pooled, 5\,\% of the no-carry loop's 6.06. It is ahead on
all eight benchmarks, and the interval excludes zero on seven (not
HumanEval).

\subsection{Training}
\label{sec:abl-train}

\paragraph{Warm start.}
We also trained the same architecture from scratch, at the same scale.
After 6{,}000 steps it reached only 0.744 and 0.716 of FT27's acceptance
(thinking off / on), with the shortfall at the first three slots. Starting
from V1 keeps what the earlier stages learned, and the new parts add to it.

\paragraph{Training to the end.}
The final drafter beats its own 6{,}000-step checkpoint by 0.168 tokens per
round on MACRO-14 [0.084, 0.258].

\section{Related work}
\label{sec:related}

\paragraph{Drafters.}
Speculative decoding~\cite{leviathan2023fast,chen2023accelerating} pairs a
target with a cheap drafter and verifies the draft losslessly. Drafters
that read the target's hidden states, such as Medusa and the EAGLE
family~\cite{cai2024medusa,li2024eagle,li2024eagle2,zhang2025hass}, draft
one token per step. Block drafters draft many positions in one forward:
DFlash and DFlash2~\cite{chen2026dflash,zlab2026dflash2} condition a block
drafter on hidden states from several target layers, and \dash{} starts
from DFlash2. Uno~\cite{sahoo2026uno,wan2026uno} instead adds a low-rank weight set to the target itself and
drafts a block from it (\cref{sec:uno}).

\paragraph{Hybrid and recurrent targets.}
Speculative decoding on targets with linear or state-space layers needs
state handling that a key-value cache does not: the state cannot be rolled
back, and each tree branch needs its own copy. SpecLA~\cite{wang2026specla}
gives a serving runtime for Gated DeltaNet targets, with tree verification
and a drafter trained on the target's recurrent features; other work
verifies trees on GDN layers as
well~\cite{ghantasala2026treewy,wang2026twig,ma2026lumotree}. Mamba
drafters~\cite{choi2025mamba} use a recurrent model as the drafter.
\dash{} differs in where the state goes: its block drafter reads the
target's GDN state directly, at four depths.

\paragraph{Tree verification.}
Verifying a tree of candidates rather than one chain raises acceptance for
the same verify
cost~\cite{miao2023specinfer,cai2024medusa,li2024eagle2,chen2024sequoia}.
\dash{} builds its tree best-first by path probability, as in
BASTION~\cite{oh2026bastion}, scored with its selector.

\paragraph{Parts we adapt.}
\dash{}'s refiner is adapted from xPress~\cite{wang2026xpress}, and its
carry of rejected positions applies carryover
drafting~\cite{koo2026carryover} to a block drafter on a hybrid target.

\section{Conclusion}
\label{sec:conclusion}
Hybrid models keep most of their context in the GDN state. Current
drafters never look at it. \dash{} does. It also drafts each block
twice, fixes up the logits, reuses the rejected positions, and verifies
a tree.

On Qwen3.8-27B, \dash{} accepts 7.07 tokens per round on average over 14
benchmarks. DFlash2 accepts 4.37. \dash{} also beats a DFlash2-style
drafter run in the same loop, on all 14. In serving it is faster than
DFlash2 in both vLLM and SGLang. And we check every output against the
target's own greedy decode.

\bibliographystyle{plainnat}
\bibliography{references}

@inproceedings{leviathan2023fast,
  title={Fast Inference from Transformers via Speculative Decoding},
  author={Leviathan, Yaniv and Kalman, Matan and Matias, Yossi},
  booktitle={International Conference on Machine Learning},
  year={2023}
}

@article{chen2023accelerating,
  title={Accelerating Large Language Model Decoding with Speculative Sampling},
  author={Chen, Charlie and Borgeaud, Sebastian and Irving, Geoffrey and Lespiau, Jean-Baptiste and Sifre, Laurent and Jumper, John},
  journal={arXiv preprint arXiv:2302.01318},
  year={2023}
}

@inproceedings{kwon2023vllm,
  title={Efficient Memory Management for Large Language Model Serving with PagedAttention},
  author={Kwon, Woosuk and Li, Zhuohan and Zhuang, Siyuan and Sheng, Ying and Zheng, Lianmin and Yu, Cody Hao and Gonzalez, Joseph E. and Zhang, Hao and Stoica, Ion},
  booktitle={Proceedings of the 29th Symposium on Operating Systems Principles},
  year={2023}
}

@inproceedings{zheng2024sglang,
  title={{SGLang}: Efficient Execution of Structured Language Model Programs},
  author={Zheng, Lianmin and Yin, Liangsheng and Xie, Zhiqiang and Sun, Chuyue and Huang, Jeff and Yu, Cody Hao and Cao, Shiyi and Kozyrakis, Christos and Stoica, Ion and Gonzalez, Joseph E. and Barrett, Clark and Sheng, Ying},
  booktitle={Advances in Neural Information Processing Systems},
  year={2024}
}

@article{cai2024medusa,
  title={Medusa: Simple {LLM} Inference Acceleration Framework with Multiple Decoding Heads},
  author={Cai, Tianle and Li, Yuhong and Geng, Zhengyang and Peng, Hongwu and Lee, Jason D. and Chen, Deming and Dao, Tri},
  journal={arXiv preprint arXiv:2401.10774},
  year={2024}
}

@article{li2024eagle,
  title={{EAGLE}: Speculative Sampling Requires Rethinking Feature Uncertainty},
  author={Li, Yuhui and Wei, Fangyun and Zhang, Chao and Zhang, Hongyang},
  journal={arXiv preprint arXiv:2401.15077},
  year={2024}
}

@article{li2024eagle2,
  title={{EAGLE-2}: Faster Inference of Language Models with Dynamic Draft Trees},
  author={Li, Yuhui and Wei, Fangyun and Zhang, Chao and Zhang, Hongyang},
  journal={arXiv preprint arXiv:2406.16858},
  year={2024}
}

@inproceedings{zhang2025hass,
  title={Learning Harmonized Representations for Speculative Sampling},
  author={Zhang, Lefan and Wang, Xiaodan and Huang, Yanhua and Xu, Ruiwen},
  booktitle={International Conference on Learning Representations},
  year={2025}
}

@article{miao2023specinfer,
  title={{SpecInfer}: Accelerating Generative Large Language Model Serving with Tree-based Speculative Inference and Verification},
  author={Miao, Xupeng and Oliaro, Gabriele and Zhang, Zhihao and others},
  journal={arXiv preprint arXiv:2305.09781},
  year={2023}
}

@article{chen2024sequoia,
  title={Sequoia: Scalable, Robust, and Hardware-aware Speculative Decoding},
  author={Chen, Zhuoming and May, Avner and Svirschevski, Ruslan and Huang, Yuhsun and Ryabinin, Max and Jia, Zhihao and Chen, Beidi},
  journal={arXiv preprint arXiv:2402.12374},
  year={2024}
}

@article{chen2026dflash,
  title={{DFlash}: Block Diffusion for Flash Speculative Decoding},
  author={Chen, Jian and others},
  journal={arXiv preprint arXiv:2602.06036},
  year={2026}
}

@misc{zlab2026dflash2,
  title={{Qwen3.8-27B-DFlash2}},
  author={{z-lab}},
  howpublished={\url{https://huggingface.co/z-lab/Qwen3.8-27B-DFlash2}},
  year={2026}
}

@article{wang2026specla,
  title={{SpecLA}: Efficient Speculative Decoding for Linear-Attention Models},
  author={Wang, Zhibin and others},
  journal={arXiv preprint arXiv:2607.16673},
  year={2026}
}

@article{ghantasala2026treewy,
  title={{TreeWY}: Speculative Verification for Gated {DeltaNet} Hybrids},
  author={Ghantasala, Sneha Murthy and others},
  journal={arXiv preprint arXiv:2608.20961},
  year={2026}
}

@article{wang2026twig,
  title={Twig: Parallel and Memory-Efficient Tree Speculative Decoding for Hybrid-Attention {LLMs}},
  author={Wang, Li and Su, Yi and Wu, Xiabao and You, Chiran and Liu, Yongchao and Qiu, Zhan and Zhang, Juelu and Zheng, Jiajun and Liu, Fangxin and Zhang, Jie and Tian, Chen and Huan, Chengying},
  journal={arXiv preprint arXiv:2608.01651},
  year={2026}
}

@article{ma2026lumotree,
  title={{LumoTree}: Path-Parallel Speculative Verification for Hybrid Language Models},
  author={Ma, Zhiyuan and others},
  journal={arXiv preprint arXiv:2609.23900},
  year={2026}
}

@article{choi2025mamba,
  title={Mamba Drafters for Speculative Decoding},
  author={Choi, Daewon and others},
  journal={arXiv preprint arXiv:2506.01206},
  year={2025}
}

@article{oh2026bastion,
  title={Bastion: Budget-Aware Speculative Decoding with Tree-structured Block Diffusion Drafting},
  author={Oh, Soowon and Cao, Nam and Kim, Yujin and others},
  journal={arXiv preprint arXiv:2605.29727},
  year={2026}
}

@article{wang2026xpress,
  title={{XPress}: Parallel Refinement for Diffusion Drafters in Speculative Decoding},
  author={Wang, Zheng and Wertheimer, Davis and Lim, Yu Chin Fabian and others},
  journal={arXiv preprint arXiv:2608.02438},
  year={2026}
}

@article{koo2026carryover,
  title={Carryover Drafting: Recycling Rejected States for Speculative Decoding},
  author={Koo, Jahyun and Woo, Sunghyeon and Kil, Jaeeun and others},
  journal={arXiv preprint arXiv:2609.14717},
  year={2026}
}

@misc{qwen2026qwen38,
  title={{Qwen3.8-Max}: A New Bar for Coding and Cowork},
  author={{Qwen Team}},
  howpublished={\url{https://qwen.ai/blog?id=qwen3.8}},
  month={August},
  year={2026},
  note={Citation given on the \texttt{Qwen/Qwen3.8-27B} Hugging Face model card}
}

@inproceedings{yang2025gated,
  title={Gated Delta Networks: Improving {Mamba2} with Delta Rule},
  author={Yang, Songlin and Kautz, Jan and Hatamizadeh, Ali},
  booktitle={The Thirteenth International Conference on Learning Representations},
  year={2025}
}

@article{qiu2026qwen38next,
  title={On the Design of {Qwen3.8-Next} Architecture: Evaluation, Efficiency, and Training Stability},
  author={Qiu, Zihan and Wang, Zekun and Li, Xiao and Li, Yanpeng and Xu, Yang and Wang, Yixuan and Zhang, Huaqing and Men, Rui and Mao, Bochao and Zhang, Chengruidong and Zhou, Fan and Luo, Hao and Huang, Haofeng and Lian, Haoran and Huang, Haoyan and others},
  journal={arXiv preprint arXiv:2608.30320},
  year={2026}
}

@article{kimi2025linear,
  title={{Kimi Linear}: An Expressive, Efficient Attention Architecture},
  author={{Kimi Team} and Zhang, Yu and Lin, Zongyu and Yao, Xingcheng and Hu, Jiaxi and Meng, Fanqing and Liu, Chengyin and Men, Xin and Yang, Songlin and Li, Zhiyuan and Li, Wentao and Lu, Enzhe and Liu, Weizhou and Chen, Yanru and Xu, Weixin and others},
  journal={arXiv preprint arXiv:2510.26692},
  year={2025}
}

@article{minimax2025minimax01,
  title={{MiniMax-01}: Scaling Foundation Models with Lightning Attention},
  author={{MiniMax} and Li, Aonian and Gong, Bangwei and Yang, Bo and Shan, Boji and Liu, Chang and Zhu, Cheng and Zhang, Chunhao and Guo, Congchao and Chen, Da and Li, Dong and Jiao, Enwei and Li, Gengxin and Zhang, Guojun and Sun, Haohai and others},
  journal={arXiv preprint arXiv:2501.08313},
  year={2025}
}

@article{lieber2024jamba,
  title={{Jamba}: A Hybrid {Transformer-Mamba} Language Model},
  author={Lieber, Opher and Lenz, Barak and Bata, Hofit and Cohen, Gal and Osin, Jhonathan and Dalmedigos, Itay and Safahi, Erez and Meirom, Shaked and Belinkov, Yonatan and Shalev-Shwartz, Shai and Abend, Omri and Alon, Raz and Asida, Tomer and Bergman, Amir and Glozman, Roman and Gokhman, Michael and Manevich, Avashalom and Ratner, Nir and Rozen, Noam and Shwartz, Erez and Zusman, Mor and Shoham, Yoav},
  journal={arXiv preprint arXiv:2403.19887},
  year={2024}
}

@misc{jordan2024muon,
  title={Muon: An Optimizer for Hidden Layers in Neural Networks},
  author={Jordan, Keller and Jin, Yuchen and Boza, Vlado and You, Jiacheng and Cesista, Franz and Newhouse, Laker and Bernstein, Jeremy},
  howpublished={\url{https://kellerjordan.github.io/posts/muon/}},
  year={2024}
}

@article{liu2025muon,
  title={Muon is Scalable for {LLM} Training},
  author={Liu, Jingyuan and Su, Jianlin and Yao, Xingcheng and Jiang, Zhejun and Lai, Guokun and Du, Yulun and Qin, Yidao and Xu, Weixin and Lu, Enzhe and Yan, Junjie and Chen, Yanru and Zheng, Huabin and Liu, Yibo and Liu, Shaowei and Yin, Bohong and He, Weiran and Zhu, Han and Wang, Yuzhi and Wang, Jianzhou and Dong, Mengnan and Zhang, Zheng and Kang, Yongsheng and Zhang, Hao and Xu, Xinran and Zhang, Yutao and Wu, Yuxin and Zhou, Xinyu and Yang, Zhilin},
  journal={arXiv preprint arXiv:2502.16982},
  year={2025}
}

@article{sahoo2026uno,
  title={Unlocking Lossless Speedups in {LLMs} via Discrete Diffusion},
  author={Sahoo, Subham Sekhar and Chen, Lingjie and Pham, Khiem and Geuter, Jonathan and Dwivedi, Chaitanya and Pimpalkhute, Varad and Akhauri, Yash and Moreno, Alexander and Yurochkin, Mikhail and Wang, Zhenting and Elhoushi, Mostafa and Dey, Nolan and Bergsma, Shane and Hestness, Joel and Thickstun, John and Xing, Eric and Liu, Zhengzhong},
  journal={arXiv preprint arXiv:2609.04010},
  year={2026}
}

@article{wan2026uno,
  title={Making Self-Drafting Fast on a Hybrid Model: A Study of {Uno} on {Qwen3.8-27B}},
  author={Wan, Li and Lu, Wentao and Clark, Jesse},
  journal={arXiv preprint arXiv:2612.33910},
  year={2026}
}

@inproceedings{zhao2024wildchat,
  title={{WildChat}: 1M {ChatGPT} Interaction Logs in the Wild},
  author={Zhao, Wenting and Ren, Xiang and Hessel, Jack and Cardie, Claire and Choi, Yejin and Deng, Yuntian},
  booktitle={The Twelfth International Conference on Learning Representations},
  year={2024}
}

@inproceedings{ding2023ultrachat,
  title={Enhancing Chat Language Models by Scaling High-quality Instructional Conversations},
  author={Ding, Ning and Chen, Yulin and Xu, Bokai and Qin, Yujia and Hu, Shengding and Liu, Zhiyuan and Sun, Maosong and Zhou, Bowen},
  booktitle={Proceedings of the 2023 Conference on Empirical Methods in Natural Language Processing},
  pages={3029--3051},
  year={2023}
}

@article{cobbe2021gsm8k,
  title={Training Verifiers to Solve Math Word Problems},
  author={Cobbe, Karl and Kosaraju, Vineet and Bavarian, Mohammad and Chen, Mark and Jun, Heewoo and Kaiser, Lukasz and Plappert, Matthias and Tworek, Jerry and Hilton, Jacob and Nakano, Reiichiro and Hesse, Christopher and Schulman, John},
  journal={arXiv preprint arXiv:2110.14168},
  year={2021}
}

@inproceedings{hendrycks2021math,
  title={Measuring Mathematical Problem Solving With the {MATH} Dataset},
  author={Hendrycks, Dan and Burns, Collin and Kadavath, Saurav and Arora, Akul and Basart, Steven and Tang, Eric and Song, Dawn and Steinhardt, Jacob},
  booktitle={Proceedings of the Neural Information Processing Systems Track on Datasets and Benchmarks},
  year={2021}
}

@misc{li2024numinamath,
  title={{NuminaMath}: The Largest Public Dataset in {AI4Maths} with 860k Pairs of Competition Math Problems and Solutions},
  author={Li, Jia and Beeching, Edward and Tunstall, Lewis and Lipkin, Ben and Soletskyi, Roman and Huang, Shengyi and Rasul, Kashif and Yu, Longhui and Jiang, Albert Q. and Shen, Ziju and Qin, Zihan and Dong, Bin and Zhou, Li and Fleureau, Yann and Lample, Guillaume and Polu, Stanislas},
  howpublished={\url{https://github.com/project-numina/aimo-progress-prize/blob/main/report/numina_dataset.pdf}},
  year={2024},
  note={Technical report}
}

@misc{numina2025numinamath15,
  title={{NuminaMath 1.5}},
  author={{Project Numina}},
  howpublished={\url{https://huggingface.co/datasets/AI-MO/NuminaMath-1.5}},
  year={2025},
  note={Hugging Face dataset}
}

@inproceedings{toshniwal2025openmathinstruct2,
  title={{OpenMathInstruct-2}: Accelerating {AI} for Math with Massive Open-Source Instruction Data},
  author={Toshniwal, Shubham and Du, Wei and Moshkov, Ivan and Kisacanin, Branislav and Ayrapetyan, Alexan and Gitman, Igor},
  booktitle={The Thirteenth International Conference on Learning Representations},
  year={2025}
}

@inproceedings{luo2024wizardcoder,
  title={{WizardCoder}: Empowering Code Large Language Models with {Evol-Instruct}},
  author={Luo, Ziyang and Xu, Can and Zhao, Pu and Sun, Qingfeng and Geng, Xiubo and Hu, Wenxiang and Tao, Chongyang and Ma, Jing and Lin, Qingwei and Jiang, Daxin},
  booktitle={The Twelfth International Conference on Learning Representations},
  year={2024}
}

@misc{theblackcat2023evolcodealpaca,
  title={evol-codealpaca-v1},
  author={{theblackcat102}},
  howpublished={\url{https://huggingface.co/datasets/theblackcat102/evol-codealpaca-v1}},
  year={2023},
  note={Hugging Face dataset}
}

@inproceedings{wei2024selfcodealign,
  title={{SelfCodeAlign}: Self-Alignment for Code Generation},
  author={Wei, Yuxiang and Cassano, Federico and Liu, Jiawei and Ding, Yifeng and Jain, Naman and Mueller, Zachary and de Vries, Harm and von Werra, Leandro and Guha, Arjun and Zhang, Lingming},
  booktitle={Advances in Neural Information Processing Systems},
  year={2024}
}

@misc{wei2024starcoder2instruct,
  title={{StarCoder2-Instruct}: Fully Transparent and Permissive Self-Alignment for Code Generation},
  author={Wei, Yuxiang and Cassano, Federico and Liu, Jiawei and Ding, Yifeng and Jain, Naman and de Vries, Harm and von Werra, Leandro and Guha, Arjun and Zhang, Lingming},
  howpublished={\url{https://huggingface.co/blog/sc2-instruct}},
  year={2024},
  note={Hugging Face blog; dataset \url{https://huggingface.co/datasets/bigcode/self-oss-instruct-sc2-exec-filter-50k}}
}

@inproceedings{yuan2025eurus,
  title={Advancing {LLM} Reasoning Generalists with Preference Trees},
  author={Yuan, Lifan and Cui, Ganqu and Wang, Hanbin and Ding, Ning and Wang, Xingyao and Shan, Boji and Liu, Zeyuan and Deng, Jia and Chen, Huimin and Xie, Ruobing and Lin, Yankai and Liu, Zhenghao and Zhou, Bowen and Peng, Hao and Liu, Zhiyuan and Sun, Maosong},
  booktitle={The Thirteenth International Conference on Learning Representations},
  year={2025}
}

@misc{codeparrot2022githubcodeclean,
  title={github-code-clean},
  author={{CodeParrot}},
  howpublished={\url{https://huggingface.co/datasets/codeparrot/github-code-clean}},
  year={2022},
  note={Hugging Face dataset}
}

@article{xu2024perfectblend,
  title={The Perfect Blend: Redefining {RLHF} with Mixture of Judges},
  author={Xu, Tengyu and Helenowski, Eryk and Sankararaman, Karthik Abinav and Jin, Di and Peng, Kaiyan and Han, Eric and Nie, Shaoliang and Zhu, Chen and Zhang, Hejia and Zhou, Wenxuan and Zeng, Zhouhao and He, Yun and Mandyam, Karishma and Talabzadeh, Arya and Khabsa, Madian and Cohen, Gabriel and Tian, Yuandong and Ma, Hao and Wang, Sinong and Fang, Han},
  journal={arXiv preprint arXiv:2409.20370},
  year={2024}
}

@misc{labonne2024openperfectblend,
  title={{Open-PerfectBlend}},
  author={Labonne, Maxime},
  howpublished={\url{https://huggingface.co/datasets/mlabonne/open-perfectblend}},
  year={2024},
  note={Hugging Face dataset}
}

@inproceedings{zheng2023judging,
  title={Judging {LLM}-as-a-Judge with {MT-Bench} and {Chatbot Arena}},
  author={Zheng, Lianmin and Chiang, Wei-Lin and Sheng, Ying and Zhuang, Siyuan and Wu, Zhanghao and Zhuang, Yonghao and Lin, Zi and Li, Zhuohan and Li, Dacheng and Xing, Eric P. and Zhang, Hao and Gonzalez, Joseph E. and Stoica, Ion},
  booktitle={Advances in Neural Information Processing Systems, Datasets and Benchmarks Track},
  year={2023}
}

@inproceedings{dasigi2021qasper,
  title={A Dataset of Information-Seeking Questions and Answers Anchored in Research Papers},
  author={Dasigi, Pradeep and Lo, Kyle and Beltagy, Iz and Cohan, Arman and Smith, Noah A. and Gardner, Matt},
  booktitle={Proceedings of the 2021 Conference of the North American Chapter of the Association for Computational Linguistics: Human Language Technologies},
  pages={4599--4610},
  year={2021}
}

@inproceedings{cohan2018discourse,
  title={A Discourse-Aware Attention Model for Abstractive Summarization of Long Documents},
  author={Cohan, Arman and Dernoncourt, Franck and Kim, Doo Soon and Bui, Trung and Kim, Seokhwan and Chang, Walter and Goharian, Nazli},
  booktitle={Proceedings of the 2018 Conference of the North American Chapter of the Association for Computational Linguistics: Human Language Technologies, Volume 2 (Short Papers)},
  pages={615--621},
  year={2018}
}

@inproceedings{huang2021govreport,
  title={Efficient Attentions for Long Document Summarization},
  author={Huang, Luyang and Cao, Shuyang and Parulian, Nikolaus and Ji, Heng and Wang, Lu},
  booktitle={Proceedings of the 2021 Conference of the North American Chapter of the Association for Computational Linguistics: Human Language Technologies},
  pages={1419--1436},
  year={2021}
}

@inproceedings{fabbri2019multinews,
  title={{Multi-News}: A Large-Scale Multi-Document Summarization Dataset and Abstractive Hierarchical Model},
  author={Fabbri, Alexander and Li, Irene and She, Tianwei and Li, Suyi and Radev, Dragomir},
  booktitle={Proceedings of the 57th Annual Meeting of the Association for Computational Linguistics},
  pages={1074--1084},
  year={2019}
}

@misc{wikimedia2023wikipedia,
  title={Wikimedia Downloads},
  author={{Wikimedia Foundation}},
  howpublished={\url{https://huggingface.co/datasets/wikimedia/wikipedia}},
  year={2023},
  note={Hugging Face dataset, 20231101 dump; source \url{https://dumps.wikimedia.org}}
}

\appendix
\section{Evaluation protocol details}
\label{app:protocol}

\paragraph{Reference decode.}
For every prompt we first run the target alone, with no drafter, at
temperature 0. We run it twice: once with deterministic kernels and once
with the default ones. We keep both outputs, and the target's logits at
every position.

\paragraph{The check.}
We compare each output of a speculative run with both reference outputs,
token by token. There are three outcomes:
\begin{itemize}
  \item Identical: the output matches a reference exactly.
  \item Floor: against at least one reference, the output first differs
    where the target is at a tie. That means the emitted token's logit is
    within 2 bf16 ulps of the reference's top-1 logit at that position.
    Two kernel paths of the same model can break such a tie either way,
    so this is not an error of the drafter.
  \item Not floor: any other divergence. We withhold that prompt from the
    run and report it.
\end{itemize}

The margin is tight. Real divergences sit far above it: in one earlier
loop they had a median of 10 ulps and a maximum of 103. bf16 ties are not
rare on this target. In one 24-prompt reference run, the top two logits
were exactly equal at 58 of 5{,}947 positions.

\paragraph{Determinism.}
Target-only and DFlash2 runs give the same output bits every time.
\dash{} in a serving engine does not always: the drafted tree can differ
from run to run, which changes the verify forward's shape and so its
rounding at a tie. We checked every run-to-run difference we saw. All of
them were floor cases.

\paragraph{Pairing and intervals.}
Every comparison runs both drafters on the same prompts. We report the
difference in accepted tokens per round with a 95\,\% percentile
bootstrap over prompts. For the main tables we use 2{,}000 resamples, and
MT-Bench is resampled by question, so its two turns stay together. For
the ablations we use 10{,}000 resamples with seed 0. Each resample
recomputes accepted tokens per round as total accepted over total rounds.

\end{document}